\documentclass[letterpaper,twocolumn,10pt]{article}
\usepackage{usenix2019_v3}
\usepackage{graphicx}
\usepackage{amsmath}
\usepackage{enumitem}
\setlist{nosep,leftmargin=*}
\usepackage{algorithm}
\usepackage{algpseudocode}
\usepackage{booktabs}
\usepackage{subcaption}

\newcommand{\sys}{Tarot}
\newcommand{\basesys}{Early filter}

\begin{document}
\date{}
\title{\Large \bf \sys: Optimizing RL Post-Training with\\Predictive Filter and Group-Utility-Aware Scheduler}

\author{
{\rm Gangmuk Lim$^{1*\dagger}$}
\quad
{\rm Aneesh Durg$^{2*\dagger}$}
\quad
{\rm Brighten Godfrey$^{1}$}
\\[2pt]
{\rm Christopher J. Rossbach$^{2,3}$}
\quad
{\rm Aashaka Shah$^{4\ddagger}$}
\quad
{\rm Roshan Dathathri$^{4}$}
\\[4pt]
{\normalsize\rm $^{1}$University of Illinois Urbana-Champaign \quad $^{2}$University of Texas at Austin \quad $^{3}$Microsoft \quad $^{4}$Microsoft Research}
}
\maketitle
{\renewcommand{\thefootnote}{\fnsymbol{footnote}}%
\footnotetext[1]{Co-first authors.}%
\footnotetext[2]{Work done primarily during an internship at Microsoft Research.}%
\footnotetext[3]{Now at Mirendil.}}
\suppressfloats[t]

\begin{abstract}
Large Language Models (LLMs) are post-trained with Reinforcement Learning (RL) to improve their performance on specific tasks. In group-based RL methods, {\it rollout} generates multiple {\it trajectories} per prompt, forming a group; during {\it training}, the model learns from differences in the rewards among trajectories in the same group.
Prior systems reduce the time to complete a trajectory or a group, but groups where all trajectories succeed or all fail teach the model nothing.
Post-training systems discard such groups after rollout, yet generating them costs as much as generating any other group.

We present \sys{}, a set of plugins to the rollout system that reduce wasted rollout work and improve post-training \emph{goodput}.
\sys{} uses the initial trajectories of a group to predict whether the group is \emph{useful} to the trainer and discards groups that are unlikely to be useful. The predictor is based on simple decision trees that are learned during rollout, so it adapts to both the current model and the dataset.
Furthermore, \sys{} prioritizes groups based on their arrival order and predicted usefulness, and schedules each trajectory with its group's priority.
On up to 16 NVIDIA H100 GPUs, \sys{} improves the end-to-end post-training time for the same training steps by 1.21$\times$ on average across four workloads compared to the state-of-the-art, while preserving accuracy.
For Qwen3-8B on 8 H100 GPUs with the Terminal-Bench dataset, \sys{}
reaches the same accuracy level 1.52$\times$ faster, reducing the time to reach it from 29.6 hours to 19.5 hours.
\end{abstract}

\section{Introduction}
\label{sec:intro}

Reinforcement Learning (RL) post-training is essential to enhance the performance of
Large Language Models (LLMs) on complex tasks, such as
mathematics~\cite{dolci-rl-zero-math}, coding~\cite{swe-smith}
and terminal use~\cite{terminal-bench}.
Frontier LLMs~\cite{deepseek-r1,maithinking1}
use hundreds or thousands of GPUs for days or weeks at a time
to post-train the next version of the model.
A typical group-based RL workflow consists of two phases: \emph{rollout} and \emph{training}.
The rollout phase samples a group of responses or \emph{trajectories} for each prompt using the current model.
The training phase updates the model by scoring each trajectory's \emph{reward} against the others in its group and learning from the different rewards and responses.
Rollout takes 63 to 87\% of a training step in single-turn reasoning workloads~\cite{seer,rollpacker,tlt,rhymerl}, and over 95\% once trajectories reach 32,000 tokens~\cite{rhymerl}. In several multi-turn agentic workloads, it takes 70 to 95\% of the time~\cite{rose,pearl,selectiverollout}.
Rollout dominates post-training time~\cite{semianalysis-rl}, even when rollout and training are run asynchronously.

\begin{figure}[t]
\centering
\begin{subfigure}[t]{0.48\columnwidth}
\includegraphics[width=\linewidth]{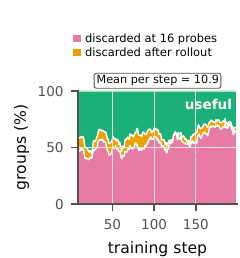}
\caption{Groups.}
\end{subfigure}\hfill
\begin{subfigure}[t]{0.48\columnwidth}
\includegraphics[width=\linewidth]{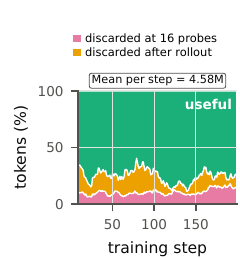}
\caption{Generated tokens.}
\end{subfigure}
\caption{Wasted rollout work per post-training step for Qwen3-8B with Terminal-Bench on 8 H100 GPUs (heuristic early filter, group size = 128, experimental setup in \S\ref{sec:exp-setup}): only  useful groups and their tokens (green) are sent to the trainer.
Mean number of groups and generated tokens on the top.
}
\label{fig:intro-waste}
\end{figure}

Existing rollout schedulers~\cite{verl,slime,rollpacker,thunderagent,tlt} have explored system optimizations to improve the trajectory or group completion latency or throughput in rollout,
but they miss a key factor in group-based RL methods:
if the trajectories in a group do not vary in their rewards, then the trainer does not learn anything from it, so that group is not \emph{useful} to the trainer and is discarded after rollout.
The \emph{group pass rate} is the percentage of its trajectories that pass.
DAPO~\cite{dapo} discards groups if their group pass rate is either 0\% or 100\% and
MAI-Thinking-1~\cite{maithinking1}
discards groups if their group pass rate is below 0.1 or above 0.8.
Such groups are common.
Late in training on math problems, only 20\% of groups are useful~\cite{greso}, and
in our evaluation,
only 37\% of the groups were useful on average for one workload (Figure~\ref{fig:intro-waste}a).
Generating tokens for groups that are not useful wastes rollout resources and increases time to accuracy.
We define \emph{post-training goodput} as the rate of generating useful tokens, the tokens of useful groups, in rollout.

Two recent works~\cite{greso,maithinking1} try to reduce wasted rollout work
by avoiding the generation of non-useful groups.
GRESO~\cite{greso} skips a prompt before generating it if the prompt was not useful in a previous epoch (each epoch processes the entire dataset). However, it can skip prompts only after the first epoch,
which limits its benefit, because post-training for just one or a few epochs is common; moreover, its decision could be wrong because the model has changed significantly since the previous epoch.
MAI-Thinking-1~\cite{maithinking1} uses a heuristic called \emph{early filter}.
It first schedules only a small subset of each group (16 out of 128).
We term these trajectories as \emph{probes}.
Once all the probes for that group are generated, it schedules the rest of the group if and only if the probes' pass rate is in a conservative range (0.05 to 0.8).
We term the trajectories of a group that are scheduled after this early filter as \emph{retainees}.
Early filter reduces wasted work because a few completed trajectories already show how hard a prompt is for the current model, so most non-useful groups are discarded before generating all their trajectories (Figure~\ref{fig:intro-waste}a).
However, there is still a significant amount of wasted work.
While post-training Qwen3-8B with Terminal-Bench using early filter, 25\% of all generated tokens were not useful, and about half of those were only discarded after rollout (Figure~\ref{fig:intro-waste}b).
Moreover, because early filter schedules retainees only after all probes are completed, it increases the useful group completion latency substantially (up to $2\times$ in the worst case, and up to $1.85\times$ in practice in our experiments).

To reduce wasted rollout work and improve post-training goodput, we could discard or retain groups with fewer probes than early filter, but this is challenging.
First, the smaller number of probes may be too small a sample size and may yield a noisy estimate of the group pass rate.
If we stagger the scheduling of probes such that we schedule a few and wait for all of them to finish before scheduling more, then it adds to the group completion latency as each set is limited by its slowest probe, which hurts post-training goodput.
Instead, if we schedule all the probes and consider only the fastest probes for the filter, the group pass rate estimate may be biased towards shorter responses.
For example, for the Terminal-Bench~\cite{terminal-bench} workload in Figure~\ref{fig:intro-waste}, the first two finished trajectories of a useful group overstate its pass rate by 12 percentage points.
Finally, both smaller number and fastest subset of probes are more sensitive to the workload and the model as the model drifts during training.
We analyze the Terminal-Bench workload
(\S\ref{sec:workload})
to determine the factors that impact group pass rates.

In this paper, we introduce a \emph{predictive filter} that uses simple learned models to filter groups based on their fastest few completed probes.
Our key observation is that a group's first few completed trajectories have more useful information than just their observed successes and failures.
This information can help improve group pass rate prediction.
For example, the length of completed trajectories can be observed in single-turn workloads.
Multi-turn agent tasks have even more useful information in their trajectories
such as the number of tool calls, the outcomes of those tool calls, and changes in tool call outcomes over different turns.
In our analysis, a model with these features could predict usefulness of groups with an area under the ROC curve (AUC) of 0.81 once \emph{just two probes} have finished, against 0.70 when only their pass rate was used.
During the warmup phase (i.e., first few steps of post-training) that uses heuristic early filter,
for each $k$ number of probes that we want to filter on (say, $k=$ 2, 4, and 8 out of 128),
we use the features listed above to learn gradient-boosted decision trees to predict a probability that the group will be useful.
The decision trees are also updated periodically to adapt to the updated model used in rollout.
After the warmup phase, we continue to schedule the same number of probes but after each $k$ probes are finished, we decide whether to discard that group (and abort the remaining trajectories if any), schedule more trajectories, or wait for more information.
The decision relies on weighing the predicted probability that the group will be useful against the observed average costs of useful group completions,
so it does not need to tune a range of pass rates for each workload.

Probes and retainees contend for the same resources.
Existing rollout and inference schedulers~\cite{lmetric,fastserve,ltr,parrot,verl,slime,rollpacker,thunderagent,tlt} do not differentiate between them and do not differentiate between trajectories from different groups.
While predictive filtering reduces wasted rollout work, post-training goodput is still lost as existing schedulers are neither utility-aware nor group-aware.
We introduce a \emph{group-utility-aware scheduler} that assigns the same priority to all trajectories in a group such that groups admitted earlier have higher priority and a group's priority is bumped up when it is retained.
The scheduler also throttles the percentage of groups that have retainees so that new probes are not starved.
Both put together improve post-training goodput.

We present \sys{}, a set of plugins to the rollout system that reduces wasted rollout work and improves post-training goodput: a predictive filter and a group-utility-aware scheduler.
\sys{} is built on top of Slime~\cite{slime}.
On up to 2 machines each with 8 NVIDIA H100 GPUs and on four post-training workloads, \sys{} improves the end-to-end time for the same training steps by 1.21$\times$ on average, compared to the early filter heuristic implemented in the same system, while preserving accuracy.
It improves the time to a target accuracy by 1.39$\times$ on average.
When post-training Qwen3-8B with Terminal-Bench~\cite{terminal-bench} on 8 H100 GPUs, \sys{} completes 200 training steps in 23.9 hours instead of 31.3 hours (1.31$\times$ faster) with similar accuracy, and reaches a validation accuracy of 0.807 in 19.5 hours instead of 29.6 hours for early filter (1.52$\times$ faster).

\begin{figure}[t]
\centering
\includegraphics[width=\linewidth]{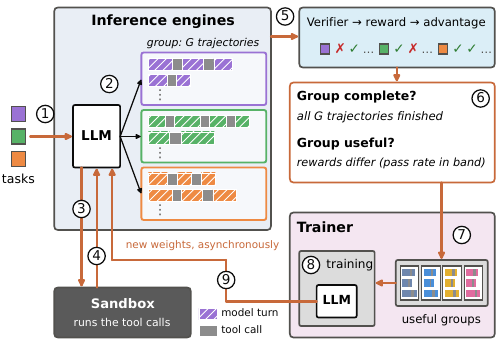}
\caption{The asynchronous RL post-training workflow.}
\label{fig:workflow}
\end{figure}

\section{Background and Motivation}
\label{sec:background}

In this section, we will briefly describe the post-training workflow (\S\ref{sec:bg-grpo}) and motivate the problem (\S\ref{sec:bg-motivation}) with an example of post-training Qwen3-8B with Terminal-Bench using heuristic early filter (same as Figure~\ref{fig:intro-waste}; experimental setup in \S\ref{sec:exp-setup}).

\subsection{Group-Based RL Post-Training Workflow}
\label{sec:bg-grpo}

In asynchronous RL post-training~\cite{maithinking1}, rollout and the trainer run on separate resources and do not block each other (Figure~\ref{fig:workflow}).
(1) Rollout admits a task from the dataset while the number of admitted or in-flight tasks is below a constant. A task gives the initial prompt and any context, such as a sandbox configuration.
(2) The task is sampled $G$ times to form a group. (3, 4) For each sample, the inference engine and the sandbox alternate, generating model responses and executing tool calls, to produce a trajectory: all responses and tool outputs in sequence.
(5) A verifier scores each finished trajectory with the task's evaluation criteria.
(6) A group is complete when all its trajectories are, and \emph{useful} when its pass rate lies in a range we call the \emph{useful band}. (7) Useful groups are enqueued on the trainer, which (8) learns from a batch of them and (9) sends updated weights to the engines.
On receiving weights, an engine aborts every in-flight request and resumes it after the update. The update also clears the KV cache, so a trajectory that crosses it mixes tokens from more than one model version, and its next turn finds no cached prefix.

Frontier LLMs use group-based RL methods~\cite{dapo,rloo,drgrpo,gspo}, such as GRPO~\cite{grpo} and CISPO~\cite{cispo}. We use GRPO as the example.
GRPO scores each of a group's $G$ trajectories against the group's mean reward to get an advantage, and the trainer computes its gradient from these advantages.
If every trajectory in a group passes, or every one fails, all advantages are 0 and so is the gradient; low reward variance gives a negligible one.
Groups whose pass rate falls outside the useful band are therefore discarded after rollout.

MAI-Thinking-1~\cite{maithinking1} adds a heuristic \emph{early filter}. It first generates a few trajectories per group, the \emph{probes}, and waits for all of them to finish. It generates the rest, the \emph{retainees}, only if the probes' pass rate lies in a conservative \emph{early filter band}; such a group is a \emph{retained group}.
We use its configuration throughout: group size 128, probe size 16, useful band $[0.1, 0.8]$, early filter band $[0.05, 0.8]$.

\subsection{Post-Training Goodput}
\label{sec:bg-motivation}

Rollout generation takes most of the time in RL post-training~\cite{semianalysis-rl}.
Existing RL systems~\cite{verl,slime,rollpacker,thunderagent,seer,tlt,rhymerl,rollart,rose,pearl} have explored system optimizations to improve the efficiency of rollout.
Rollpacker~\cite{rollpacker} mitigates the impact of straggler trajectories on GPU utilization by terminating and deferring straggler requests based on sampled rollout, reordering the tasks, and batching longer trajectories together.
ThunderAgent~\cite{thunderagent} modifies the rollout scheduler to prioritize  existing trajectories over new ones, even if the existing trajectory is currently executing a tool.
However, these systems do not consider the utility of a group.

We post-trained Qwen3-8B with Terminal-Bench using heuristic early filter with a training batch size of 4.
The next batch is generated by rollout while the current one trains.
The median rollout time for generating each batch of useful groups takes 546 seconds, and training on them takes 254 seconds.
As rollout time dominates training time,
the training throughput is determined by the rate of generating useful tokens in rollout,
which we define as the \emph{post-training goodput}.
The rollout can improve the post-training goodput in only two ways:
(1) generate tokens faster or (2) increase the percentage of generated tokens that are useful
because:
\begin{equation}
  \frac{\text{useful tokens}}{\text{second}} \;=\;
  \frac{\text{generated tokens}}{\text{second}} \times
  \frac{\text{useful tokens}}{\text{generated tokens}} .
  \label{eq:throughput}
\end{equation}

\paragraph{Wasted rollout work.}
This impacts the second factor of Eq.~\ref{eq:throughput}. A group is useful only if its pass rate is within the useful band, which depends on how hard the task is for the current model. The percentage of useful groups therefore differs between datasets and models, and it drifts as the model learns.
In our Terminal-Bench workload,
25\% of all generated tokens were non-useful, but this varies over steps (Figure~\ref{fig:intro-waste}b).
About half of the non-useful tokens belong to groups that passed the early filter, generated all 128 trajectories, and had pass rate after rollout which fell outside the useful band.

\paragraph{Rollout and Inference Scheduler.}
This affects the first factor of Eq.~\ref{eq:throughput}. Engines are already busy, so rollout cannot simply run more requests: the KV cache is 79\% full at the median step, and requests wait in the engine queue at 55\% of sampled timestamps.
The default FIFO scheduler wastes this capacity in two ways.

First, it thrashes the KV cache. In a multi-turn rollout every turn resends the whole trajectory, which the engine skips recomputing only if it is still in the prefix cache. With engines near capacity, a returning turn waits behind every other waiting trajectory, so its prefix is often evicted. In our Terminal-Bench workload, 54\% of prompt tokens miss the cache and are prefilled, 5.3$\times$ as many tokens as the engines generate.

Second, it delays useful work. A probe scheduled after a retainee's last turn can delay that retainee's next turn, although the retainee is likelier to produce useful tokens. In our Terminal-Bench workload, a retainee's request takes 17 seconds to finish at the median and a probe's takes 8 seconds, although both generate about the same number of tokens. While only 37\% of all groups were useful (Figure~\ref{fig:intro-waste}a), 84\% of retained groups were, so a retainee is 2.3$\times$ as likely as a probe to generate useful tokens. Single-turn workloads have the same problem: a group's retainees can queue behind another group's newer probes.

\section{Terminal-Bench Workload Analysis}
\label{sec:workload}

\begin{figure}[t]
\centering
\begin{subfigure}[t]{0.48\columnwidth}
\centering
\includegraphics[width=\linewidth]{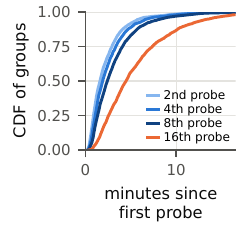}
\caption{Cumulative Distribution Function (CDF) for when a group's 2nd, 4th, 8th, and 16th probes finish after the first probe is scheduled.
}
\end{subfigure}\hfill
\begin{subfigure}[t]{0.48\columnwidth}
\centering
\includegraphics[width=\linewidth]{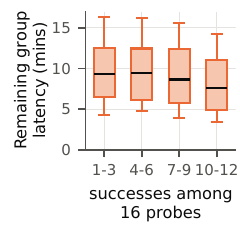}
\caption{Latency of retained groups after their probes finish, grouped by successes among their probes.
}
\end{subfigure}
\caption{Post-training Qwen3-8B with Terminal-Bench with heuristic early filter (probes = 16, group size = 128, experimental setup in \S\ref{sec:exp-setup}): (a) the filter decides long after the first few probes finish and (b) the cost of retained groups varies widely.
}
\label{fig:motivation-ef}
\end{figure}

\begin{figure*}[t!]
\begin{subfigure}[t]{0.24\textwidth}
\includegraphics[width=\linewidth]{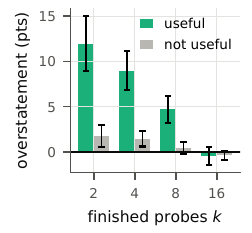}\caption{Pass bias of the fastest probes.}
\end{subfigure}\hfill
\begin{subfigure}[t]{0.24\textwidth}
\includegraphics[width=\linewidth]{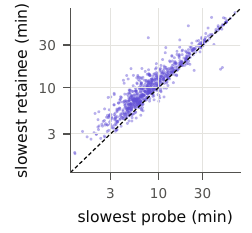}\caption{Slowest probe vs. retainee.}
\end{subfigure}\hfill
\begin{subfigure}[t]{0.24\textwidth}
\includegraphics[width=\linewidth]{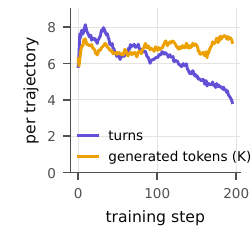}\caption{Turns and decode over training.}
\end{subfigure}\hfill
\begin{subfigure}[t]{0.24\textwidth}
\includegraphics[width=\linewidth]{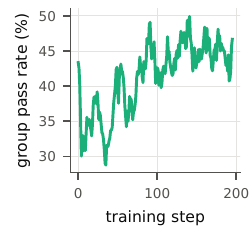}\caption{Pass rate over training.}
\end{subfigure}
\caption{
Analysis of
post-training Qwen3-8B with Terminal-Bench without early filter (experimental setup in \S\ref{sec:exp-setup}):
(a) The fastest few probes of a useful group overstate its pass rate. (b) A group's slowest probe is highly correlated with its slowest retainee. (c) Number of turns and generated tokens per trajectory drift during training. (d) Group pass rate drifts during training.
}
\label{fig:workload-group}
\end{figure*}

To motivate the design of \sys{}, we analyze two workloads.
The first workload is post-training Qwen3-8B with Terminal-Bench using heuristic early filter after 16 probes (same as Figure~\ref{fig:intro-waste}; experimental setup in \S\ref{sec:exp-setup}).
To better understand the trajectory behavior without biasing towards a heuristic,
the second workload we post-train only differs from the first one by not using early filtering
(i.e., every group generates all 128 trajectories).
In this section, we will refer to these workloads as \emph{with early filter} (Figure~\ref{fig:motivation-ef}) and \emph{without early filter} (Figures~\ref{fig:workload-outcome} and~\ref{fig:workload-group}) respectively.
We analyze four properties of the workloads and the design choice each one implies.

\subsection{Trajectory Turns and Turn Outcomes}
\label{sec:wl-trajectory}

\begin{figure*}[t]
\centering
\begin{subfigure}[t]{0.49\textwidth}
\includegraphics[width=\linewidth]{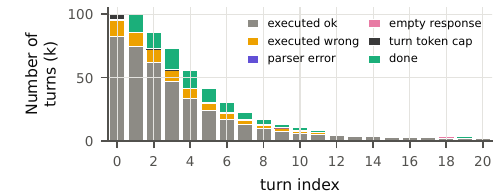}\caption{Outcome of turns at each index.}
\end{subfigure}\hfill
\begin{subfigure}[t]{0.49\textwidth}
\centering
\includegraphics[width=\linewidth]{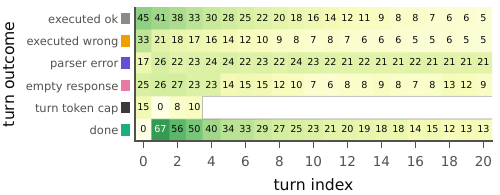}\caption{Trajectories that pass (\%) grouped by turn index and outcome.}
\end{subfigure}\hfill
\begin{subfigure}{0.97\textwidth}
\centering
\includegraphics[width=0.97\linewidth]{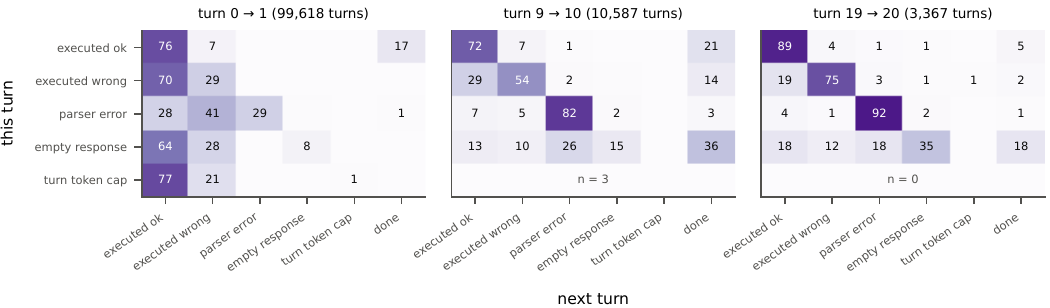}\caption{Outcome of the next turn (\%) given the outcome of this turn, at turns 0, 9 and 19.}
\end{subfigure}
\caption{
Impact of the turn index and outcome on a trajectory's reward while
post-training Qwen3-8B with Terminal-Bench without early filter (experimental setup in \S\ref{sec:exp-setup}):
(a) A turn runs a command, which succeeds (\emph{executed ok}) or fails (\emph{executed wrong}), or submits the result (\emph{done}), which ends the trajectory. Otherwise, its output cannot be parsed (\emph{parser error}), is empty (\emph{empty response}), or hits the token limit of a turn (\emph{turn token cap}).
(b) Turn outcomes and indexes shift their trajectory's chance of passing.
(c) The outcome of a turn is highly correlated with that of its previous turn.
}
\label{fig:workload-outcome}
\end{figure*}

Without early filter,
a trajectory that ends within 2 turns passes 64\% of the time, and one that takes 15 or more turns passes only 11\% of the time. A turn's outcome is also correlated with its trajectory's reward. Most turns run a command, which may succeed or fail (Figure~\ref{fig:workload-outcome}a), and a trajectory whose command at turn 0 runs without error goes on to pass 45\% of the time compared to 17\% if the command failed due to a parser error (Figure~\ref{fig:workload-outcome}b).
Failures repeat more often in later turns, so very few trajectories with a large number of turns pass.
Turn outcomes are also highly correlated with previous turn outcomes (Figure~\ref{fig:workload-outcome}c).
An ongoing trajectory thus contains a lot of reward-correlated information. \sys{}'s predictive filter uses the turn counts and command outcomes of all of a group's probes, including ongoing ones (\S\ref{sec:design-prediction}).

\subsection{Fastest Probes vs. All Probes}
\label{sec:wl-evidence}

Without early filter,
trajectories that pass are shorter: 4 turns at the median against 6 for failed ones.
Consequently, the first probes of a group to finish more often pass.
With early filter, groups discarded by the early filter may be \emph{useful}.
We randomly sample 16 trajectories for each group from the traces without early filter,
where we know whether a group is \emph{useful} or not, to emulate early filter.
In useful groups, the pass rate of the first 2 of them to finish overstates the final pass rate by 12 percentage points, of the first 4 by 9 and of the first 8 by 5 (Figure~\ref{fig:workload-group}a).
The bias is small in the discarded groups.
There is no bias once all 16 have finished; i.e., 16 trajectories drawn at random quite closely represent an unbiased sample of the group.
However, waiting for such an unbiased sample costs time.
With early filter, the median group latency for the 16 probes
is 2.8$\times$ more than that for its 2 fastest probes (Figure~\ref{fig:motivation-ef}a).
\sys{} therefore retains or discards groups
when 2, 4, and 8 probes finish using a predictive filter (\S\ref{sec:design-prediction}).

\begin{figure*}[t]
\centering
\includegraphics[width=\textwidth]{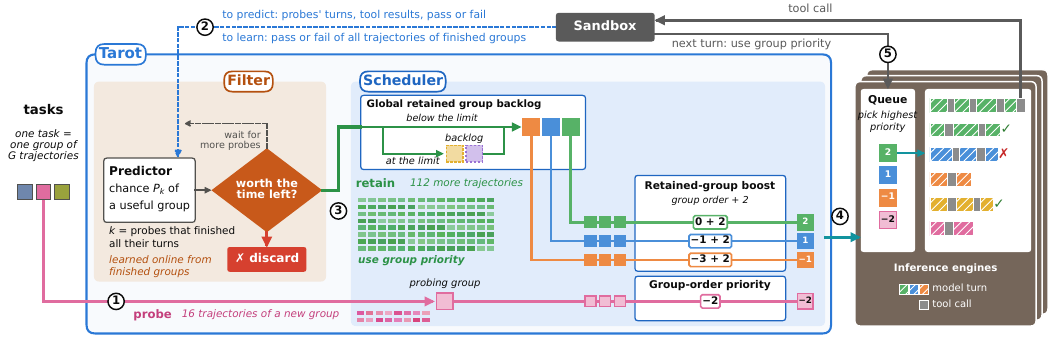}
\caption{\sys{} consists of a predictive filter that retains or discards groups and a group-utility-aware scheduler that assigns priorities to requests and routes them to inference engines. Each inference engine uses the priorities to schedule requests in its queue.}
\label{fig:system-overview}
\end{figure*}

\subsection{Cost of Useful Group Completions}
\label{sec:wl-cost}

When requests are served in arrival order, the turns of different trajectories interleave and evict each other's KV cache from the inference engine, so a returning turn often has to prefill them again.
With early filter, which uses a FIFO scheduler, more than half of the prompt tokens miss the KV cache (\S\ref{sec:bg-motivation}).
Moreover, even if the scheduler prioritizes trajectories in arrival order and uses the same priority for all turns in a trajectory (like in ThunderAgent~\cite{thunderagent}),
probes of a new group could be scheduled before retainees of the group that just finished its probes,
which delays useful group completions (\S\ref{sec:bg-motivation}).
Hence, \sys{} uses a group's arrival order as the priority for all turns in all of its trajectories (\S\ref{sec:design-scheduling}).

With early filter, the latency of retained groups after all probes finish differs 4.1$\times$ between the 10th and the 90th percentile, from 3.9 to 15.8 minutes, and the pass count of the probes is only weakly correlated with it (Figure~\ref{fig:motivation-ef}b).
Yet heuristic early filter retains any group with 1 to 12 successes, irrespective of its cost.
A group is completed only when its slowest trajectory is, so that trajectory determines the group's cost.
A group's slowest probe and slowest retainee have a rank correlation of 0.92 across groups, and the slowest retainee is 1.21$\times$ slower than the slowest probe at the median.
If we predicted remaining retained group latency as 1.21$\times$ that of the slowest probe, the slowest retainee is off by only 15\% in the median group, compared to 48\% when every group is assumed to have the same remaining latency as the median slowest probe.
\sys{} therefore estimates each group's cost from its own probes (\S\ref{sec:design-pricing}).
In any case, the remaining group latency for retained groups is quite high (Figure~\ref{fig:motivation-ef}b), so \sys{} bumps the priority of retained groups in its scheduler (\S\ref{sec:design-scheduling}).

\subsection{Drift in the Workload During Training}
\label{sec:wl-drift}

The model changes at every training step, and the workload changes with it. Without early filter, the mean number of turns per trajectory falls from 7.1 in the first third of the steps to 4.8 in the last third while the decode tokens per trajectory stay near 7K (Figure~\ref{fig:workload-group}c), and the mean pass rate rises from 0.36 to 0.45 (Figure~\ref{fig:workload-group}d).
A reward prediction model fitted early may not fit later, and a new task set has no earlier run to fit one on, so \sys{} learns its prediction models and costs online from the current step and refits them as it goes (\S\ref{sec:design-pricing}).

\section{Design of \sys{}}

In this section, we provide an overview of \sys{}'s design (\S\ref{sec:design-overview})
and describe the key components of \sys{}: the filtering policy (\S\ref{sec:design-filtering}) and scheduler (\S\ref{sec:design-scheduling}).
\sys{} applies to both single-turn and multi-turn (or agentic) workloads.
We then describe how we adapt its components specifically for single-turn workloads (\S\ref{sec:single-turn}).

\subsection{Overview of \sys{}}
\label{sec:problem}
\label{sec:design-overview}
\label{sec:design-multiturn}

\sys{} aims to improve post-training goodput (\S\ref{sec:bg-motivation}) while preserving accuracy.
\sys{} is designed as a set of components that plug into existing rollout systems (Figure~\ref{fig:system-overview}):
a predictive filter and a group-utility-aware scheduler.
When a subset of a group's probes finish,
the predictive filter (\S\ref{sec:design-filtering}) decides about that group using metadata about the probes that finished and the probes in progress.
It retains the group and schedules the rest of its trajectories if it is highly likely to be useful.
It discards the group and aborts any remaining trajectories only if the chance of the group being useful is not worth the time needed to generate the rest of its trajectories.
Otherwise, it waits for more probes to finish.
It also uses the trajectories' metadata to learn models to predict whether a group is useful.
The group-utility-aware scheduler (\S\ref{sec:design-scheduling}) sets a group's priority using its arrival order and assigns that priority to all requests of its trajectories.
When a group is retained by the predictive filter, it is either put in the global backlog of retained groups or scheduled based on the backlog size and the percentage of in-flight groups that are retained.
When a retained group is scheduled, the priority for the group and consequently its requests are bumped by a constant.
The scheduled requests are then routed to one of the inference engines.
We select the least loaded engine for a new trajectory and select the engine that executed the previous turn for a returning trajectory, but any existing inference router~\cite{preble,lmetric,lodestar} could be used.

Figure~\ref{fig:system-overview} shows the workflow of groups in \sys{}.
(1) A newly admitted group's probes are sent to the scheduler which assigns the group's arrival order as their priority. (2) The filter's predictor reads the probes' metadata as they finish turns on the sandbox, and decides to retain their group, discard their group, or wait for more probes. (3) Retained groups are sent to the scheduler, which either places them in a backlog or schedules them. A retained group's priority is bumped up and retainees use that priority when they are scheduled.  (4) The requests are routed to the inference engines and wait in the engines' queue -- each engine picks the highest priority request from its queue. (5) The next turn of a trajectory returns from the sandbox and is scheduled with the same priority as before.

\subsection{Predictive Filter}
\label{sec:design-filtering}

We predict the probability $P_k$ of a group being useful after $k$ finished probes (\S\ref{sec:design-prediction}) and use it to filter groups (\S\ref{sec:design-pricing}).

\subsubsection{Predicting Useful Groups}
\label{sec:design-prediction}

\paragraph{Features.}
As discussed in \S\ref{sec:wl-trajectory}, trajectories contain information correlated with rewards.
\sys{} measures each probe's reward, length, number of turns, tokens generated per turn, tool output size, and how many of its commands ran, failed or could not be parsed.
For a running probe, it measures the same quantities over the turns so far.
The predictor sees statistics of these measurements over the probes, their mean, standard deviation, maximum and 90th percentile, computed separately over the finished and the running probes, together with group totals for the finished probes.
We intentionally used the statistics to keep the input the same size irrespective of $k$ and the order in which $k$ probes finished but still let the model know the distribution of each instead of the point values.
These features help more when fewer probes have finished (\S\ref{sec:wl-evidence}).
In a replay of the run without early filter, they classify groups as useful or not for the fastest $k$ probes better than randomly sampling the same number of trajectories from the group (Table~\ref{tab:info}).

\begin{table}[t]
\centering
\small
\begin{tabular}{@{}rcccc@{}}
\hline
 & \multicolumn{2}{c}{First $k$ finished probes} & \multicolumn{2}{c}{$k$ random trajectories} \\
\cmidrule(lr){2-3}\cmidrule(lr){4-5}
$k$ & \shortstack{Pass\\count} & \shortstack{Features of\\all 16 probes} & \shortstack{Pass\\count} & \shortstack{Features of\\the $k$} \\
\hline
2  & 0.70 & \textbf{0.81} & 0.66 & 0.73 \\
4  & 0.78 & \textbf{0.87} & 0.80 & 0.83 \\
8  & 0.90 & \textbf{0.91} & 0.90 & \textbf{0.91} \\
\hline
\end{tabular}
\caption{Area Under the Curve (AUC) for different models that predict whether a group is useful using a replay of 784 groups of the run without early filter in \S\ref{sec:workload}, fitted on the first 392 and scored on the last 392. Left: the first $k$ of the 16 probes to finish, by their pass count and by the features of all 16 probes (finished or not). Right: $k$ finished trajectories drawn at random from the group's 128, by their pass count and by their features alone (mean of 10 samples; std = $\le0.02$).
}
\label{tab:info}
\end{table}

\paragraph{Models.}
The pass count for the $k$ finished probes $s_k$ is already known, so the model estimates only the unknown part, the pass rate $\hat f$ of the unfinished $G-k$ trajectories, where $G$ is the group size.
\sys{} trains separate decision tree models~\cite{friedman2001gbm} for each $k$ because $k$ finished probes' pass rate overstates the group's pass rate by different amounts (Figure~\ref{fig:workload-group}a).
When all $K$ probes have finished, classifying groups as useful or not using only their pass count is as good as using all their features (AUC 0.96 against 0.95 for 16 probes in the same replay as Table~\ref{tab:info}).
Hence, we use models only when $k < K$.

\paragraph{Probability distribution of group being useful.}
A group pass rate estimated near the edge of the useful band can be noisy.
\sys{} weighs $P_k$ against the group's cost when it decides whether to discard or retain the group (\S\ref{sec:design-pricing}), so $P_k$ must be a probability that accounts for how uncertain the pass rate of the $G-k$ unfinished trajectories is, an uncertainty that is higher when fewer probes have finished.
To model this uncertainty, \sys{} describes the number $X$ of their passes with a beta-binomial distribution, a binomial whose pass rate is itself uncertain.
\begin{gather}
  X \sim \mathrm{BetaBinomial}(G-k,\ a,\ b), \nonumber\\
  P_k = \Pr\!\left[\, \lceil \rho_{\min} G \rceil \le s_k + X \le \lfloor \rho_{\max} G \rfloor \,\right],
  \label{eq:pk}
\end{gather}
where $[\rho_{\min}, \rho_{\max}]$ is the useful band ($[0.1, 0.8]$ from~\cite{maithinking1})
and $a$ and $b$ are the shape parameters of the beta distribution of that pass rate (pseudo-counts of passes and failures).
When $k < K$, $a = \hat f n_k$ and $b = (1-\hat f) n_k$ where
$n_k$ is the confidence in the model's estimate $\hat f$ for $k$.
When $k \geq K$, $a = a_K + s_K$ and $b = b_K + k - s_K$,
where $a_K$ and $b_K$ are a beta prior on the pass rate, fitted to the pass rates of recent groups (Online Learning, \S\ref{sec:design-prediction}).

\paragraph{Online Learning.}

The predictor needs to be specific to the workload and the model at its current point in post-training as the model drifts during training (\S\ref{sec:wl-drift}).
\sys{} starts with no data and learns everything during the post-training run.
During a warmup phase of the first few training steps, it runs early filter~\cite{maithinking1} unchanged and learns from the groups that early filter decides.
After that, every 10 steps, it refits the predictors and its confidences $n_k$ and estimates $a_K$ and $b_K$
using statistics of the observed groups in the last 50 steps.
Each $n_k$ is fitted to the model's observed errors of the recent groups.
A model that has been accurate gets a large $n_k$ and a sharp $P_k$.
A model with large errors gets a small $n_k$, which keeps $P_k$ near the middle.
$a_K$ and $b_K$ are fitted using the group pass rates of recent groups.
Thus, the fit follows the model as it trains.
A refit takes about 10 seconds on a CPU in the background and does not block rollout.

\subsubsection{Filtering Policy}
\label{sec:design-pricing}

We use probe size $K = 16$ and group size $G = 128$ to describe our policy.
\sys{} filters when 2, 4, 8, and 16 probes have finished, where it can retain or discard groups.
It also filters when 32 and 64 trajectories have finished, where it can only discard groups.
To decide, \sys{} weighs the expected remaining cost of the probes $C_K$ or the retainees $C_{G-K}$ against the expected benefit of keeping the group $B_k$.
Let $t$ be the group's current latency
(time since the first probe was scheduled).

\paragraph{Remaining cost of probes and retainees.}
We maintain the following observed data in a rolling window (50 steps):
the number of useful groups $n_{useful}$,
the number of all groups $n_{total}$,
the average latency of all groups $t^{avg}_G$,
the average latency of $K$ probes $t^{avg}_K$,
the average latency of $G-K$ retainees $t^{avg}_{G-K}$.
We estimate the remaining cost of probes by:
\begin{equation}
  C_K = t^{avg}_K - t.
  \label{eq:probe-cost}
\end{equation}
Estimating the cost of retainees using only their mean latency can be noisy (\S\ref{sec:wl-cost}), so we instead use the latency of probes:
\begin{equation}
  C_{G-K} = t * \frac{t^{avg}_{G-K}}{t^{avg}_K}.
  \label{eq:retainee-cost}
\end{equation}

\paragraph{The benefit of a useful group.}
It is more beneficial to retain a group when there are fewer useful groups than non-useful groups; that is, when the ratio of total to useful groups is higher.
To normalize this to costs, which use latency as its unit, we multiply this with the average latency of a group:
\begin{equation}
  B_{useful} = t^{avg}_G* \frac{n_{total}}{n_{useful}} .
  \label{eq:useful-group}
\end{equation}
In our Terminal-Bench workload, $B_{useful}$ rises by 28\% from steps 20--99 to the last 100 steps (\S\ref{sec:eval-online}).
$B_{useful}$ rises when useful groups become rare,
which should increase the benefit of keeping a group, so:
\begin{equation}
  B_k = P_k * B_{useful}
  \label{eq:benefit}
\end{equation}

\paragraph{Cautious discards, confident retains when $k < K$.}
An early discard eliminates the remaining cost of the probes, so we do it if and only if the benefit of keeping it is lower: $B_k < C_K$.
The rule is cautious by construction because a correct discard saves at most the unfinished probes while a wrong one loses a useful group.
In a replay of the run without early filter, a correct discard saves 5 to 8\% of the generated tokens of a useful group.
At the other end, a group with $P_k > 0.9$ is retained at once.
In replay, such groups ended useful 95 to 100\% of the time.
A group that meets neither test waits.

\paragraph{More confident discards and retains when $k \geq K$.}
Retaining a group costs as much as its slowest retainee,
which is typically more than its slowest probe (\S\ref{sec:wl-cost}).
The slower a group's probes ran, the more certain \sys{} must be before retaining it.
However, we do not want to discard a group only due to it being costly,
especially as we have more confidence in our estimates once $k \geq K$.
We therefore set a cap of $0.95$ on the cost of a useful group and discard a group if and only if:
\begin{equation}
  \min\!\left( C_{G-K},\ 0.95\, B_{useful} \right) > B_k.
  \label{eq:commit}
\end{equation}
Otherwise, we retain the group.

\paragraph{No ranges to tune.}
\sys{} does not rely on an early filter band like prior work~\cite{maithinking1}.
Instead, it uses the useful band of the training recipe (\S\ref{sec:bg-grpo})
to predict whether the group is useful (Eq.~\ref{eq:pk}).
Its fixed settings for any workload are the probe size (16), when to probe (2, 4, 8, 16, 32, 64), the early retention threshold (0.9), and the cap for later discards (0.95).

\subsection{Group-Utility-Aware Scheduler}
\label{sec:design-scheduling}

Probes and retainees contend for shared resources.
Only retained groups reach the trainer, but every retained group needs to be probed first.
For improving post-training goodput, the system should make progress on both.
A scheduler that runs only probes delivers no group to the trainer, and one that runs only retainees will take longer to find another retained group once they finish.
\sys{}'s group-utility-aware priority scheduler addresses them by deciding the order in which the engines serve requests and how the limit on in-flight tasks is divided between retained groups and probing groups.

\paragraph{Group-order priority.}
A turn reuses its trajectory's earlier turns, its prefix, only if the engine still holds the prefix in its KV cache.
When the cache is full, the requests of other trajectories served between two turns of a trajectory evict its prefix.
Under request arrival order (FIFO), the requests of different trajectories interleave with each other and cause cache thrashing.
A returning turn often has to prefill its prefix again, which evicts the prefixes of others in turn.
In the worst case, no returning turn finds its prefix cached.

\sys{} solves this with a simple but effective scheduling policy (Figure~\ref{fig:system-overview}) built on priorities.
The idea is to keep the engine on the same groups until they finish.
The cache cannot hold every prefix, so the order of service decides whose prefixes it holds.
A fixed order of groups serves the same groups first at every turn, so the turns of their trajectories run close together and their prefixes stay cached until the groups finish and the next ones take their place.
The trajectories of a group are also served together, so its last trajectory does not wait behind the requests of later groups.
With less prefill to recompute, the engines finish groups sooner.
Rollout can afford to make the later groups wait because no single request has a deadline (unlike inference).

\sys{} tracks which group each request belongs to and gives the request the priority of its group.
It keeps a counter that starts at 0 and decreases by one each time a group is admitted, and group $g$ takes the counter's value $c_g$ as its priority.
The engine serves the waiting request with the highest priority first, so the requests of earlier groups go first, and it serves requests with equal priority in arrival order.

\paragraph{Retained-group boost.}
The group priority already serves a retained group ahead of every group admitted after it.
The groups admitted before it may still be probing and they stay ahead of it.
\sys{} therefore increases the priority of a group by 2 when it is retained.
The priority depends only on when a group was admitted and whether it is retained, so the scheduler needs neither the filter's $P_k$ nor a model of trajectory length.
The priority increase is only two, so a retained group passes only the probing group admitted just before it and draws level with the one before that.
A probing group therefore stays ahead of every group admitted more than two places after it.

With early filter in both runs, retained-group boost raises the share of prompt tokens served from the cache from 46\% under FIFO to 78\%, and a group takes 846 seconds from its first probe to its last trajectory instead of 958 (\S\ref{sec:eval-e2e}).
The gain is larger under \sys{}'s filter, which retains groups earlier and so runs more trajectories at once (\S\ref{sec:eval-time}).

\paragraph{Global retained group backlog.}
Probing and retained groups share the same limit on in-flight tasks and the priority serves retained groups first.
A new group can start its probes only when another group finishes.
If retained groups fill the in-flight tasks, probing would stop.
Once those groups finish,
the engines would then need to run many probes
before a useful group can reach the trainer.
\sys{} therefore throttles retained groups.
It does not schedule retained groups if they hold a large percentage (e.g., 75\%) of the in-flight tasks.
Instead, it puts the group on its backlog
and schedules probes from a new group.
We limit the backlog size (e.g., 50\% of the in-flight tasks)
and when the backlog becomes full, we no longer throttle retained groups
but we schedule a retained group from the backlog (FIFO) and enqueue the newly retained group into the backlog.

\subsection{Adaptations to Single-Turn Workloads}
\label{sec:single-turn}

\begin{table*}[t]
\centering
\small
\setlength{\tabcolsep}{2.3pt}
\begin{tabular}{@{}ll|rrr|rr|r|r@{}}
\hline
 Workload & System & \multicolumn{3}{|c|}{After training steps} & \multicolumn{2}{c|}{Time to accuracy} & Rollout & Training \\
(model; rollout + trainer GPUs) &  & Steps & Time (hrs) & Accuracy & Target & Time (hrs) & Tput (toks/s) & Goodput (toks/s) \\
\hline
Terminal-Bench & \basesys{} (baseline) & 200 & 31.3 & 0.799 & 0.807 & 29.6 & 8,143 & 6,056 \\
\quad (Qwen3-8B; 4 + 4) & \sys{} & 200 & \textbf{23.9 (1.31\texttimes)} & 0.830 & 0.807 & \textbf{19.5 (1.52\texttimes)} & \textbf{10,532 (1.29\texttimes)} & \textbf{7,740 (1.28\texttimes)} \\
\hline
SWE-smith & \basesys{} (baseline) & 100 & 53.4 & 0.358 & 0.373 & 43.8 & 6,788 & 3,926 \\
\quad (Qwen3.5-9B; 8 + 8) & \sys{} & 100 & \textbf{44.4 (1.20\texttimes)} & 0.382 & 0.373 & \textbf{25.9 (1.69\texttimes)} & \textbf{8,019 (1.18\texttimes)} & \textbf{4,657 (1.19\texttimes)} \\
\hline
DeepScaleR & \basesys{} (baseline) & 60 & 13.9 & 0.705 & 0.706 & 13.1 & 15,881 & 8,651 \\
\quad (Qwen3-8B; 4 + 4) & \sys{} & 60 & \textbf{12.2 (1.14\texttimes)} & 0.712 & 0.706 & \textbf{11.4 (1.15\texttimes)} & 15,479 (0.97\texttimes) & \textbf{9,922 (1.15\texttimes)} \\
\hline
Dolci & \basesys{} (baseline) & 60 & 14.0 & 0.646 & 0.646 & 14.0 & 14,787 & 8,929 \\
\quad (Qwen3-8B; 4 + 4) & \sys{} & 60 & \textbf{11.6 (1.20\texttimes)} & 0.655 & 0.646 & \textbf{11.6 (1.20\texttimes)} & 14,919 (1.01\texttimes) & \textbf{10,749 (1.20\texttimes)} \\
\hline
\end{tabular}
\caption{\sys{} and \basesys{} for group size $G=128$ on H100 GPUs.
\sys{}'s improvement over \basesys{} is in brackets.
The target is the highest accuracy that \basesys{} reaches.
}
\label{tab:summary}
\end{table*}

Single-turn workloads are those where the model is not allowed to make tool calls during rollout.
Due to this,
the predictive filter has far fewer features for single-turn workloads (\S\ref{sec:design-prediction}).
In addition, unfinished trajectories do not provide any reward-correlated information for single-turn workloads,
so the predictor only extracts features from completed trajectories.
On the other hand, latencies of single-turn trajectories that are scheduled at the same time are primarily driven by their response length.
To exploit this useful signal in response length and to mitigate the lack of features, we modify probing, filtering, and scheduling for single-turn datasets as follows.
(1) We use the same probe size of 16 as in multi-turn, but we only schedule 8 probes initially.
(2) We skip the first filter; i.e., we start
when 4 probes finish instead of 2.
When 4 probes finish, if the length of all probes is greater than 98\% of the maximum response length, then we classify that group as a {\em long group}.
(3) When 8 probes finish, if the group is a long group and if all its probes fail, then we discard the group; otherwise, we do the usual {\em cautious discard} or {\em confident retain} (\S\ref{sec:design-pricing}) -- if it's neither, then we schedule the rest of the probes.
(4) Whenever a long group is retained, we only schedule 8 retainees at a time.
This yields resources to faster groups, at the cost of higher latency, and possibly more staleness, for the long group itself.
It also lowers the redundant work done by a long group if it is eventually discarded.
This yields a large positive impact on training time as longer groups present more risk -- they consume a larger fraction of resources, so mispredictions (to retain instead of discard) in the filter cost more.

\section{Evaluation}
\label{sec:eval}

In this section, we first describe our experimental setup (\S\ref{sec:exp-setup}). Then we answer four questions. Does \sys{} reduce post-training time at similar accuracy across workloads (\S\ref{sec:eval-e2e})? How much do \sys{}'s filter and scheduler each contribute (\S\ref{sec:eval-e2e})? Where does the gain come from (\S\ref{sec:eval-time})? Do \sys{}'s decisions stay accurate as the model changes, and is learning during the run as good as a predictor trained in advance (\S\ref{sec:eval-online})?

\subsection{Experimental Setup}
\label{sec:exp-setup}

\paragraph{Workloads and setup.}
We evaluate \sys{} on four workloads.
1) \emph{Terminal-Bench}~\cite{terminal-bench} is a multi-turn agentic benchmark in which the model solves tasks with shell commands.
2) \emph{SWE-smith}~\cite{swe-smith} is a multi-turn benchmark in which the model fixes bugs in a code repository.
3) \emph{DeepScaleR}~\cite{deepscaler} is a single-turn math dataset of about 40 thousand competition problems (AIME, AMC, Omni-MATH and Still).
4) \emph{Dolci} is a single-turn math dataset, the math part of Dolci RL-Zero~\cite{dolci-rl-zero-math}.
The model writes one response and a rule-based checker compares its final answer with the reference answer, so a trajectory is a success or a failure.
We hold out 256 unique problems (every duplicate of a held-out problem is removed from training) and report the model's accuracy on them every 5 steps.
We post-train Qwen3-8B~\cite{qwen3} on Terminal-Bench, DeepScaleR and Dolci, and Qwen3.5-9B~\cite{qwen3.5} on SWE-smith, on 8 or 16 H100 GPUs split equally between rollout and training (Table~\ref{tab:summary}).
Multi-turn runs allow up to 24 turns, 8K tokens per turn, and a 32K token context, with at most 10 groups in flight. Single-turn runs generate one response of up to 8K tokens, with at most 32 groups in flight. On the single-turn workloads both systems run with 512 requests per engine and a global batch size of 512.
Training is asynchronous: the engines generate the next step's trajectories while the trainer updates the model, and token-level truncated importance sampling (weights capped at 2.0) corrects for the policy lag.
We implement both \basesys{} and \sys{} in Slime~\cite{slime}, an open-source RL framework.

\paragraph{Systems.} We compare \sys{} against \basesys{}, the heuristic early filter of MAI-Thinking-1's post-training recipe~\cite{maithinking1} with the default FIFO scheduler (\S\ref{sec:bg-grpo}). \sys{}'s scheduler is on from the first step, and its filter is the same as the baseline's for (warmup) the first 10 steps on the multi-turn workloads and the first 5 on the single-turn workloads. On Terminal-Bench, DeepScaleR and Dolci we also ablate \sys{}'s two components: \emph{\sys{} scheduler only} (\sys{}'s scheduler with the baseline's filter) and \emph{\sys{} filter only} (\sys{}'s filter with the default FIFO scheduler).

\paragraph{Metrics.}
All training time we report is end-to-end, including warmup.
Accuracy is evaluated separately (not timed) at periodic intervals, on a held-out subset of the tasks in the dataset.
We report the post-training time and evaluation accuracy for the same number of training steps along with the time to a target accuracy.
The target is the highest accuracy that \basesys{} reaches on that workload.
We also report the rollout throughput and training goodput as the rate of total generated tokens and total useful tokens (tokens of useful groups) respectively.
Group completion latency is the time from group admission to all of its trajectories finishing.

\begin{figure*}[t]
\centering
\includegraphics[width=\textwidth]{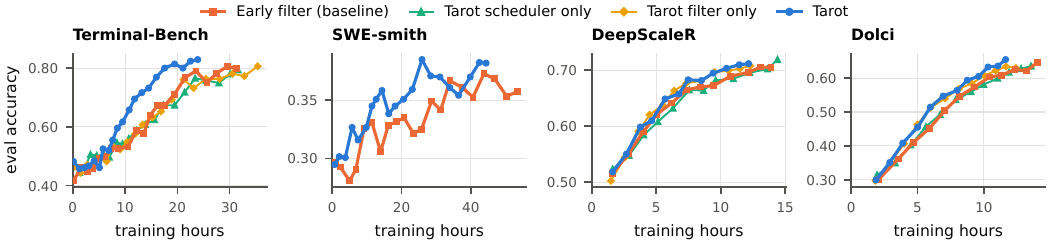}
\caption{Time to accuracy for \sys{} and \basesys{}.
Terminal-Bench, DeepScaleR and Dolci also show each of \sys{}'s two components alone.
}
\label{fig:eval-acc}
\label{fig:eval-time}
\end{figure*}

\begin{figure*}[t]
\centering
\includegraphics[width=\textwidth]{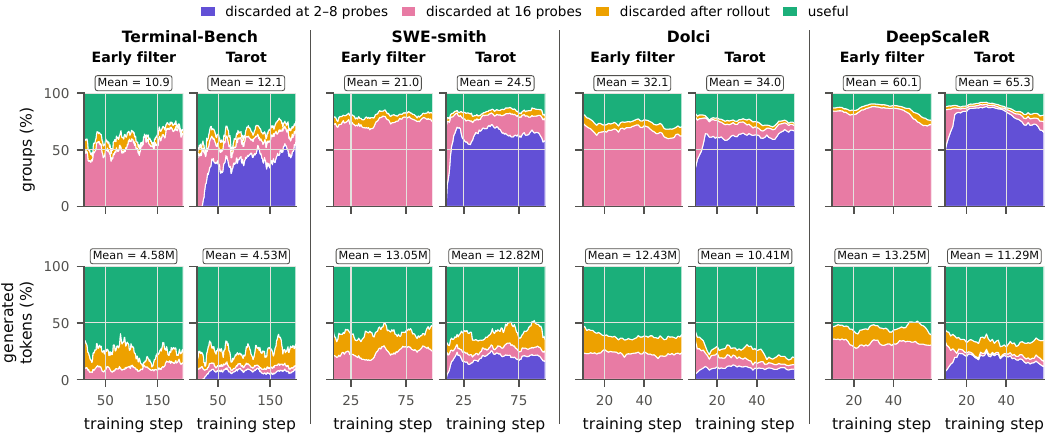}
\caption{Useful and discarded groups (top) and tokens (bottom) as a percentage in 10-step windows; each box gives the mean number of groups or generated tokens per training step. Terminal-Bench \basesys{} is the run of Figure~\ref{fig:intro-waste}.
}
\label{fig:eval-useful}
\end{figure*}

\subsection{End-to-End Results}
\label{sec:eval-e2e}
\label{sec:eval-singleturn}

\paragraph{Training time and time to accuracy.} \sys{} completes the same training steps in less time on every workload, 24\% less on Terminal-Bench, 17\% on SWE-smith, 13\% on DeepScaleR, and 17\% on Dolci (Table~\ref{tab:summary}).
On average, \sys{} is 1.26$\times$ faster on the multi-turn workloads and 1.17$\times$ on the single-turn workloads.
This gain comes from higher goodput, which we analyze in \S\ref{sec:eval-time}.
\sys{} needs no more steps than \basesys{} to reach the target accuracy on any workload. After the same number of steps its accuracy is higher on the multi-turn workloads (0.830 against 0.799 on Terminal-Bench, 0.382 against 0.358 on SWE-smith) and within 0.01 on the single-turn workloads.
\sys{} reaches the target sooner on every workload (Figure~\ref{fig:eval-acc}).
On Terminal-Bench it reaches 0.807 after 19.5 hours against 29.6 (1.52$\times$ faster).
On SWE-smith it reaches 0.373 after 25.9 hours against 43.8 (1.69$\times$ faster).
On DeepScaleR it reaches 0.706 after 11.4 hours against 13.1 (1.15$\times$ faster), and on Dolci it reaches 0.646 after 11.6 hours against 14.0 (1.20$\times$ faster).
On average, \sys{} reaches the target accuracy 1.60$\times$ sooner on the multi-turn workloads and 1.18$\times$ on the single-turn workloads.

\paragraph{Ablations.}
Together, \sys{}'s filter and scheduler give the largest speedup on all three workloads, 1.31$\times$ on Terminal-Bench, 1.14$\times$ on DeepScaleR, and 1.20$\times$ on Dolci (Figure~\ref{fig:eval-acc}).
On Terminal-Bench, every turn reuses the context of the earlier turns. \sys{}'s filter retains groups early, so more trajectories run at once, and \sys{}'s scheduler keeps their context in the KV cache. The hit rate rises from 46\% to 82\%, and goodput to 1.28$\times$.
Without \sys{}'s scheduler, the additional trajectories (345 on average against 300 with \basesys{}) compete for the cache. The hit rate falls to 34\%, goodput to 0.93$\times$, and the speed to 0.88$\times$ that of \basesys{}.
Without \sys{}'s filter, the hit rate is still 78\%, but groups are retained later and fewer trajectories run at once (283 against 313 with both), so goodput reaches only 1.08$\times$. The trajectories are also 9\% longer in this run, so training takes about as long as with \basesys{} (0.99$\times$).

On DeepScaleR and Dolci, most of the gain comes from \sys{}'s filter, which alone is 1.13$\times$ faster than \basesys{} on both. It raises the share of useful tokens from 54\% to 62\% on DeepScaleR and from 60\% to 67\% on Dolci.
\sys{}'s scheduler alone changes little (0.97$\times$ and 1.03$\times$), because a single-turn trajectory has no earlier turns to keep in the cache.

\subsection{Detailed Analysis}
\label{sec:eval-time}

\begin{figure}[t]
\centering
\includegraphics[width=\columnwidth]{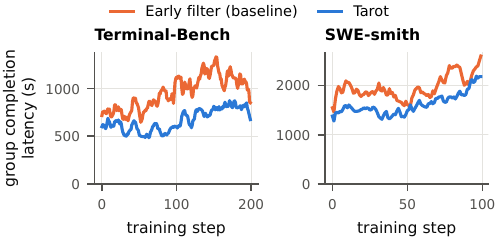}
\caption{Useful group completion latency: the mean over the useful groups of each training step, smoothed over 10 steps.}
\label{fig:eval-latency}
\end{figure}

\begin{figure}[t]
\centering
\includegraphics[width=\columnwidth]{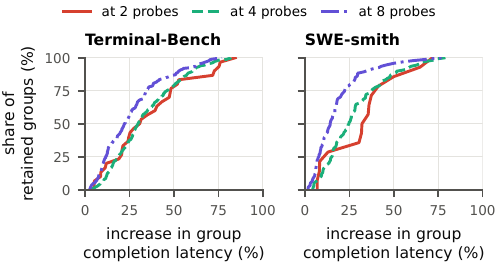}
\caption{Cumulative Distribution Function (CDF) of early retained groups for the increase in group completion latency if they were only retained after 16 probes, grouped by the number of probes at which \sys{} retained them.}
\label{fig:eval-early-commit}
\end{figure}

\begin{figure}[t]
\centering
\includegraphics[width=\columnwidth]{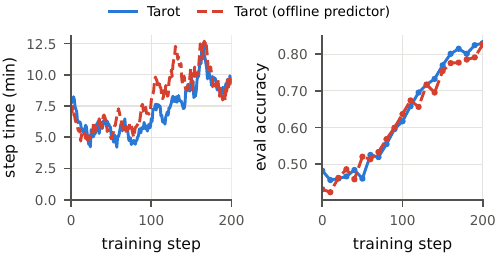}
\caption{\sys{} on Terminal-Bench with the predictor it learns during the run and with a predictor trained offline: time and accuracy of each training step (smoothed over 10 steps).}
\label{fig:eval-offline}
\end{figure}

\paragraph{Where goodput comes from.}
\sys{}'s goodput is 1.28$\times$ that of \basesys{} on Terminal-Bench, 1.19$\times$ on SWE-smith, 1.15$\times$ on DeepScaleR, and 1.20$\times$ on Dolci (Table~\ref{tab:summary}).
Goodput is the rate of generating useful tokens, so it grows when the engines generate tokens faster or when more of the tokens are useful (Eq.~\ref{eq:throughput}).

On Terminal-Bench and SWE-smith, the engines generate 1.29$\times$ and 1.18$\times$ the tokens per second, for two reasons. First, the share of prompt tokens served from the KV cache rises from 46\% to 82\% on Terminal-Bench and from 63\% to 71\% on SWE-smith, so the engines spend less time on prefill and more on generation. Second, \sys{} retains groups early, so more trajectories run at once, 313 on average instead of 300 on Terminal-Bench and 314 instead of 289 on SWE-smith.
The share of useful tokens stays about the same, from 74.4\% to 73.5\% on Terminal-Bench and from 57.8\% to 58.1\% on SWE-smith.

On DeepScaleR and Dolci, the share of useful tokens rises from 54\% to 64\% and from 60\% to 72\%, while the engines generate about the same number of tokens per second (0.97$\times$ and 1.01$\times$).
\sys{} discards most groups (76\% and 56\%) when 4 or 8 of their 16 probes finish, while \basesys{} waits for all 16, so each group discarded during probing costs 43\% and 33\% fewer tokens.
On Dolci, \sys{} also drops fewer groups after retaining them (11\% of the retained groups against 21\%).

\paragraph{Useful groups and tokens.} \sys{} discards groups earlier than \basesys{}, and its early discards lose few useful groups. On Terminal-Bench, \basesys{} decides every group at 16 probes (Figure~\ref{fig:intro-waste}), while \sys{} discards 40\% of all groups at 2 to 8 probes (Figure~\ref{fig:eval-useful}).

\paragraph{Group completion latency.} \sys{} reduces the average group completion latency of useful groups by 30\% on Terminal-Bench and 18\% on SWE-smith compared to \basesys{} (Figure~\ref{fig:eval-latency}). Three effects shorten \sys{}'s groups.
First, the engines prefill less, because the scheduler serves groups in a fixed order and keeps their prefixes cached (\S\ref{sec:design-scheduling}). On Terminal-Bench 82\% of prompt tokens are served from the KV cache against 46\%, and the engines prefill 1.8 tokens for every generated token against 5.3.
Second, retainees wait less in the engine queue, because each request carries its group's priority and a retained group's turns go ahead of new probes (\S\ref{sec:design-scheduling}). A retainee's request finishes in 5.9 seconds at the median, against 16.8 seconds with \basesys{}.
Third, the predictor retains a group as soon as it is confident, without waiting for all 16 probes (\S\ref{sec:design-filtering}). Of the groups \sys{} retains, 47\% are retained before their 16th probe finishes, which starts their remaining trajectories 144 seconds earlier at the median. If these groups were filtered only at 16 probes, their latency would be 27\% higher at the median and up to 85\% higher (Figure~\ref{fig:eval-early-commit}). On SWE-smith, \sys{} retains 44\% early and starts the rest 276 seconds earlier, and the latency would be 19\% higher.

\subsection{Online Learning}
\label{sec:eval-online}

\paragraph{Ground truth.}
Accuracy of \sys{}'s predictor cannot be fully measured in a normal run. A useful group that \sys{} discards (a false negative) never runs to its end, so its outcome is unknown. To evaluate accuracy fairly, we run \sys{} in shadow mode, where it logs every decision but discards nothing, so every group runs all its trajectories. The predictor learns only from the groups it would have retained, as in a normal run.
In this run, on Terminal-Bench with a group size of 64, \sys{} discards 82\% of the non-useful groups and 13.5\% of the useful ones, and neither rate drifts during training.
Useful groups become more expensive to find as the model learns. It solves more tasks outright, so fewer groups end in the useful band (43\% of decided groups over steps 20--99 against 33\% over the last 100), and it takes more turns, so each group runs longer. In the Terminal-Bench run of Table~\ref{tab:summary}, the benefit of a useful group ($B_{useful}$, \S\ref{sec:design-pricing}) rises by 28\% between these periods, and the $P_k$ below which \sys{} discards a group at 16 probes (Eq.~\ref{eq:commit}) falls from 0.35 to 0.32 in response, since a borderline group becomes worth retaining when a useful one is more expensive to replace. A fixed range cannot follow such a change.

\paragraph{Online against offline predictor.} A predictor trained before the run (impractical, since it needs an earlier run) does not have a warmup phase.
We run \sys{} with such a predictor (Figure~\ref{fig:eval-offline}),
which is trained on an earlier unfiltered Terminal-Bench run of the same workload, with each group's pass rate over its 128 trajectories as ground truth.
For each group we replay its 16 probes in finish order, with the features at 2, 4, 8 and 16 finished probes.
The models are fitted once with the online learner's code and not refitted.
The offline predictor is ahead only early in the run. Over the first 20 steps, its steps take 5.8 minutes on average against 6.3. After that, the online predictor is faster, 7.3 minutes per step against 8.2, and its run takes 23.9 hours against 26.4. Accuracy rises along the same curve and ends at 0.830 instead of 0.826. Learning during the run is therefore faster overall than a predictor trained in advance at the same accuracy.

\section{Related Work}

\paragraph{RL rollout systems.}
Prior systems make rollout faster in three ways.
Some remove the idle time that long-tail trajectories cause, by regrouping long responses or by speculative decoding~\cite{rollpacker,tlt,rhymerl}.
Others assign hardware to the stages of RL training and move it to the current bottleneck~\cite{rollart,rlinf,dynarl}.
Asynchronous RL systems and frameworks~\cite{areal,streamrl,slime,verl} decouple rollout from training so that neither waits for the other.
\sys{} runs in this setting and is built on one of them~\cite{slime}.
All of them try to finish the rollout work sooner, but they still generate every group.
\sys{} is complementary. It decides which groups are worth generating and in which order.

\paragraph{Scheduling for LLM inference.}
In online serving, where a user waits for each response, inference schedulers reorder requests inside an engine~\cite{fastserve,ltr}, route requests across engines by cached prefix and load~\cite{preble,lmetric,lodestar}, or schedule the calls of one agent together~\cite{parrot,autellix,thunderagent}.
They optimize the latency or throughput of individual requests or agentic programs (akin to multi-turn trajectories in rollout), but do not directly improve the rate of useful groups sent to the trainer like \sys{}.
They can be combined with \sys{} to further improve goodput.

\paragraph{Predicting group or trajectory properties.}
Learning to Rank~\cite{ltr} showed that LLM serving throughput can be increased by predicting relative ranks across requests.
RL offers additional signals to produce better estimates by inferring trends across groups and across weight updates.
Seer~\cite{seer} observes that the responses to the same prompt have similar lengths and patterns, and uses this to schedule requests and to guide speculative decoding.
\sys{} reads the same signal, a group's first trajectories, but predicts a different property, whether the group will be useful to the trainer.
Prior work that targets usefulness differs in when it decides.
After generation, dynamic sampling in DAPO~\cite{dapo} discards zero-variance groups, which saves training but not rollout.
Before generation, PCL~\cite{pcl} trains a second model of the policy's size to predict a prompt's pass rate.
GRESO~\cite{greso}, MoPPS~\cite{mopps} and DPS~\cite{dps} predict it with lighter models from the reward history of earlier steps.
These methods need a second large model or earlier visits of the same prompt.
During generation, early filter~\cite{maithinking1} probes each group and continues it only if the probes' pass rate is in a fixed range.
\sys{} also decides during generation.
It reads the running trajectories as well as the finished ones, learns its predictor during the run, and uses its decisions to prioritize requests.

\section{Conclusion}
In group-based RL post-training, the trainer learns only from groups whose trajectories differ in reward, yet rollout spends much of its resources generating groups that the trainer cannot learn from.
\sys{} is a set of plugins to the rollout system that reduces this wasted work and improves post-training goodput.
Its predictive filter learns during the run to discard or retain a group from its first few probes, and its group-utility-aware priority scheduler treats all requests of a group alike and serves retained groups ahead of new probes.
Together they improve the training time for the same training steps by 1.26$\times$ on average and the time to accuracy by 1.60$\times$ on average over heuristic early filter on two multi-turn workloads, and by 1.17$\times$ and 1.18$\times$ on average on two single-turn workloads.

\section{AI Acknowledgment}
\label{sec:conclusion}
Coding agents were used to aid development of much of the \sys{} implementation.
AI tools also assisted with editing the paper's text.
We (the authors) edited and reviewed all AI output.

\end{document}